\documentclass[letterpaper]{article} 
\usepackage[preprint]{aaai2027}  
\copyrighttext{Accepted to the AAAI-27 Workshop on Neuro-Symbolic AI in Large Foundation Models (NeSy-FM).}  
\usepackage[hyphens]{url}  
\usepackage{graphicx} 
\usepackage{natbib}  
\usepackage{caption} 
\usepackage{booktabs}
\usepackage{tabularx}
\usepackage{amsfonts,amssymb,amsmath}
\newcommand{\nineThr}{67.1}

\newcommand{\nineTabu}{11.0}
\newcommand{\nineRefine}{65.3}

\newcommand{\nineHiN}{15}
\newcommand{\nineHiOk}{14}

\newcommand{\probeBoards}{18}
\newcommand{\probeTopMargin}{14}

\newcommand{\probeTopPfSep}{7}

\newcommand{\unitTopHard}{1/8}

\newcommand{\cellTopHard}{7/8}

\newcommand{\probeLinearDigitHard}{49.6}
\newcommand{\probeLinearForcedAuc}{0.995}

\newcommand{\probeMlpDigitHard}{53.5}
\newcommand{\probeMlpForcedAuc}{0.999}

\newcommand{\probeBaseDigitHard}{47.2}
\newcommand{\probeBaseForcedAuc}{0.945}
\newcommand{\probeNTrain}{45{,}524}

\newcommand{\benchProbeLinAllSolved}{22/60}

\newcommand{\benchProbeLinVEasySolved}{20/20}

\newcommand{\benchProbeLinVHardSolved}{1/20}

\newcommand{\benchProbeLinVAllSolved}{23/60}

\newcommand{\probeDevVzeroSolved}{0/24}

\newcommand{\genQwenDirectNatural}{47/60}

\newcommand{\genQwenThinkGen}{16.5k}
\newcommand{\genQwenThinkNatural}{3/60}
\newcommand{\genQwenThinkGivens}{21/60}
\newcommand{\genQwenThinkMin}{15}

\newcommand{\ZOneDbSolved}{27/200}

\newcommand{\ZOursSolved}{61/200}
\newcommand{\ZOursMatched}{15/50}

\newcommand{\ZOursMedium}{15/56}
\newcommand{\ZOursLarge}{1/40}
\newcommand{\ZOursXl}{0/40}

\newcommand{\ZQDirectSolved}{66/200}

\newcommand{\ZQThinkMatched}{33/50}

\newcommand{\ZQThinkLarge}{5/10}
\newcommand{\ZQThinkXl}{2/10}
\newcommand{\ZQThinkGenSmall}{1.2k}

\newcommand{\ZQThinkGenMedium}{3.9k}

\newcommand{\ZQThinkGenLarge}{6.8k}

\newcommand{\ZQThinkCutXl}{6/10}

\newcommand{\benchBestEasySolved}{12/20}

\newcommand{\benchBestMediumSolved}{3/20}

\newcommand{\benchBestAllSolved}{15/60}

\newcommand{\benchMargEasySolved}{10/20}

\newcommand{\benchBaseAllAcc}{25.8}

\newcommand{\benchOneDbAllAcc}{42.7}

\newcommand{\vnineRawTop}{4}
\newcommand{\vnineRawTopShare}{26}
\newcommand{\vnineCells}{2{,}994}
\newcommand{\vnineAucWords}{0.89}
\newcommand{\vnineAucMarginDev}{0.94}

\newcommand{\xiLookCorrect}{683}
\newcommand{\xiLookTotal}{683}

\newcommand{\xiHiddenCorrect}{43}
\newcommand{\xiHiddenTotal}{53}
\newcommand{\xiHiddenPct}{81}
\newcommand{\xiOtherCorrect}{46}
\newcommand{\xiOtherTotal}{86}
\newcommand{\xiOtherPct}{53}
\newcommand{\xiHiddenHardCorrect}{3}
\newcommand{\xiHiddenHardTotal}{6}
\newcommand{\xiOtherAvail}{54}
\newcommand{\xiFirstErrAll}{50}
\newcommand{\xiFirstErrOther}{40}

\newcommand{\xiNakedAvailHard}{56}
\newcommand{\xiVerifyChecks}{6{,}615}
\newcommand{\xiVerifyRight}{6{,}611}
\newcommand{\xiVerifyFP}{0}
\newcommand{\xiVerifyFN}{4}
\newcommand{\xiWhichRight}{1{,}548}
\newcommand{\xiWhichTotal}{1{,}549}

\newcommand{\xiTokPerQuery}{515}
\newcommand{\xiTokOurs}{1.21M}
\newcommand{\xiTokHeads}{0.57M}
\newcommand{\xiQThinkCut}{57}

\newcommand{\xiPBestOneshot}{p<0.001}
\newcommand{\xiPBestQThink}{p<0.001}
\newcommand{\xiPBestMargin}{p=0.23}
\newcommand{\xiPHeadsBest}{p=0.04}
\newcommand{\xiPZOursOneshot}{p<0.001}
\newcommand{\xiPZThinkOurs}{p<0.001}
\newcommand{\xiPZDirectOurs}{p=0.57}

\newcommand{\xiZDevFive}{26/100}
\newcommand{\xiZDevEight}{29/100}
\newcommand{\xiHeadParams}{35{,}850}

\newcommand{\para}[1]{\paragraph{#1}}
\title{Reasoning Without Generation:\\
Constraint Solving with a Frozen Decision Model and a Symbolic Controller}
\author{
    Deepak Babu Piskala
}
\affiliations{
    Independent Researcher, Seattle, WA, USA
}

\begin{document}
\maketitle

\begin{abstract}
Most language-model reasoning methods have the model write. We ask how far a frozen 4B decision model, which
returns only a calibrated distribution over caller-supplied options and generates no text, can solve multi-step
constraint problems.
A symbolic controller owns the state, schedules queries, and locks and erases answers, but never checks a constraint
or removes an option; every judgment comes from the model. It does restate the digits each Sudoku unit contains, and
much of the gain depends on these unit lists. Per-solve calibration removes a label prior, and confidence-ordered
decoding, masked diffusion's adaptive unmasking schedule, locks the surest answers and re-asks. On 60 held-out
9$\times$9 puzzles this solves \benchBestAllSolved{} (95\% CI 16--37\%), while one-shot prediction and Qwen3-4B
reasoning under a 16k-token budget, which most of its chains exhaust, solve none. The model made no errors on locked
cells whose digit can be read off the unit lists (\xiLookCorrect/\xiLookTotal{}) and was right on \xiOtherPct\% of
unforced ones. Supervised readout heads raise solves to \benchProbeLinVAllSolved. On ZebraLogic the procedure more than doubles
one-shot solves (\ZOneDbSolved{} to \ZOursSolved), but Qwen3-4B with thinking solves more on 50 puzzles
(\ZQThinkMatched{} vs.\ \ZOursMatched).
\end{abstract}

\begin{figure*}[t]
\centering
\includegraphics[width=\textwidth]{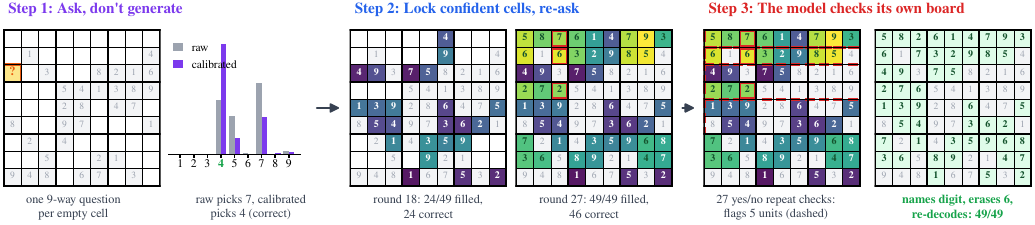}
\caption{\textbf{The procedure on one held-out puzzle,} replayed from logged decision traces
(\texttt{sudoku9-medium-test-0012}, one of the \benchBestMediumSolved{} medium test puzzles it solves). \textbf{1:} the
frozen decision model returns a distribution over the nine digits for one empty cell; dividing out its digit prior
changes the pick from 7 to the correct 4. \textbf{2:} the most confident cells are locked and the rest re-asked on the
updated board (cell colour gives the lock order, from dark purple for the first locks to yellow for the last; red
frame = wrong). \textbf{3:} the same model is asked whether each row, column and box repeats a digit and which one;
only those cells are erased and re-decoded (46/49 $\rightarrow$ 49/49 correct). No text is generated, the model is not
trained on Sudoku, and no rule code checks the board.}
\label{fig:teaser}
\end{figure*}

\section{Introduction}

Most methods for eliciting reasoning from a language model let the model \emph{write}: chain-of-thought
prompting~\citep{wei2022cot}, self-consistency over sampled chains~\citep{wang2023selfconsistency}, tree search over
thoughts written as text~\citep{yao2023tot,long2023tot} and self-refinement of the model's own
output~\citep{madaan2023selfrefine,weng2023selfverification}. All of them assume that deliberation happens in
generated tokens.

Decision models, such as the \texttt{pplx-\allowbreak decider} family~\citep{perplexity2026decider}, work differently.
They are language-model backbones fine-tuned with a small readout head to answer multiple-choice, yes/no or ordinal
questions. They return a calibrated distribution over the options the caller supplies, cannot produce free text, and
are designed as cheap routers, judges and filters in agent pipelines. In dual-process terms carried over to
AI~\citep{booch2021thinking}, each call is a \emph{System-1} judgment, a single pass with no visible intermediate
steps, and multi-step (\emph{System-2}) reasoning is usually assumed to need a model that writes its steps out.

We ask whether such a model can carry out multi-step constraint reasoning if the procedure around it only decides
which questions to ask and writes the answers back into the input (Fig.~\ref{fig:teaser}). In neuro-symbolic terms,
the procedure is a symbolic controller (schedule, lock and erase policy, verify-and-repair loop) around a neural
oracle that must apply the constraints itself: the controller states the rules and restates unit contents but never
checks or applies them. This is the neural-simulated end of a range whose other end is tool-executed reasoning with a
solver (\S\ref{sec:discussion}). We keep this boundary strict because, in a preliminary run, a rule-masking variant
solved a 9$\times$9 Sudoku perfectly, but every placement it made had a single legal option, so the code had solved
it. The restated contents list the digits that a row, column or box already contains, never those it lacks, and much
of the gain depends on these \emph{unit lists}. Our main testbed is Sudoku, where an ambiguous cell often becomes
forced once others are filled; we also apply the procedure, unchanged, to ZebraLogic logic-grid
puzzles~\citep{lin2025zebralogic}.

Besides the unit lists, the procedure uses per-solve \emph{calibration}, which removes the model's strong label prior,
and \emph{confidence-ordered decoding}, which locks the answers the model is most confident about, writes them into
the board and asks again. This is the adaptive unmasking schedule of masked diffusion
models~\citep{kim2025train,ye2025beyond}, driven here by a model never trained to denoise or to solve puzzles. On
held-out 9$\times$9 Sudoku it solves \benchBestAllSolved{} puzzles and one-shot prediction none (exact McNemar
\xiPBestOneshot). Qwen3-4B~\citep{yang2025qwen3} in thinking mode, a generative model of the same size with different
weights, also solves none, but \xiQThinkCut{} of its 60 chains hit our 16k-token budget (\S\ref{sec:sudoku}). In the
traces the model made no errors on \emph{lookups}, cells whose single legal digit can be read off their three unit
lists, and was unreliable on the rest, including \emph{exclusions}. For neuro-symbolic systems, this
suggests which judgments could be left to the 4B decision model we tested (lookups and unit-level duplicate checks, given the
restated unit lists) and which were unreliable and would go to a solver (exclusions).

\para{Contributions.} \textbf{(1)} A neuro-symbolic protocol for reasoning without generation, in which a symbolic
controller may schedule, lock and erase answers but never check or apply a constraint, and \textbf{NoGen-CSP}, a
benchmark of 3{,}000 solver-rated 9$\times$9 Sudoku puzzles with fixed splits, deterministic regeneration and logged
decision traces; we evaluate a fixed 60-puzzle test subset. \textbf{(2)} A training-free procedure (unit lists,
per-solve calibration, confidence-ordered decoding, and model self-verification as an optional repair step) and its
ablation. On 15 of the test puzzles, removing the unit lists or the iteration left none solved, removing calibration
cost 8.2 points of cell accuracy, and self-verification and the prompt ensemble were within noise
(\S\ref{sec:sudoku}). \textbf{(3)} A trace and probe analysis of where the model fails; a supervised linear head reads
forcedness from its frozen states better than its answer margin does (AUROC \probeLinearForcedAuc{} vs.\
\probeBaseForcedAuc{} on the same positions) and, used as a lock score, raises easy-puzzle solves; we report it
separately from the training-free results (\S\ref{sec:why}). \textbf{(4)} A second task, on which written reasoning
does better, and a hypothesis about \emph{when} iterated judgments help (\S\ref{sec:zebra}), with practical lessons
for non-generative reasoning (\S\ref{sec:discussion}).

\section{Setting}\label{sec:setting}

\para{Decision models and the no-rules protocol.} A decision model maps a state $s$ and a question $q$ with options
$o_1,\dots,o_K$ to a distribution $p(\cdot\mid s,q)\in\Delta^{K-1}$. We use \texttt{pplx-\allowbreak decider-\allowbreak flash-\allowbreak v1.2}, a 4B
model built on Qwen3.5-4B and distilled from 27B teachers, whose full-attention layers are noncausal over the whole
request and whose 255-way readout is applied at a marker token after each question, with a fitted
temperature~\citep{guo2017calibration,perplexity2026decider}. We
run it frozen, in FP16, on a single NVIDIA T4. The procedure around it \emph{may} render the board in any format,
restate the digits a unit (row, column or box) already contains, and choose which cells to query and lock. It \emph{may
not} compute candidate sets, check constraints, or remove options: every question offers all $n$ digits
(Appendix~\ref{app:architecture}).
The unit lists are the one part of the input the code prepares beyond rendering the board: they name the digits a unit
already contains, never those it lacks, and much of the gain depends on them (\S\ref{sec:sudoku}). We call a cell a
\emph{lookup} when its single legal digit can be read off its three unit lists (a naked single), and say that a digit
needs \emph{exclusion} when it has a single legal place in a unit while other digits remain legal in the cell (a hidden
single). Puzzle solutions are used only for scoring and, in \S\ref{sec:why}, as training labels for diagnostic heads.

\para{Benchmarks and evaluation protocol.} \textbf{NoGen-CSP} contains 3{,}000 uniquely solvable 9$\times$9 puzzles
rated by a logical solver rather than by clue count. \emph{Easy} puzzles fall to naked singles alone (36--42 givens),
\emph{medium} puzzles need hidden singles (28--33 givens), and \emph{hard} puzzles cannot be solved by singles at all
(minimal, 21--28 givens; median 656 backtracking nodes vs.\ 42 for easy). Splits are 700/100/200 per level, and no two
puzzles share a solution grid even up to digit relabelling, so there is no leakage between splits. A further 1{,}000
4$\times$4 puzzles were used only for exploration. Generation is deterministic from published seeds and reproduces the
data byte-for-byte. Every design choice was tuned on 24 dev puzzles and reported once on 60 test puzzles (20 per level
of the 600-puzzle test split), with Wilson intervals for solve rates and exact McNemar tests for paired comparisons.
\textbf{ZebraLogic}~\citep{lin2025zebralogic} contains 1{,}000 logic-grid puzzles from 2$\times$2 to 6$\times$6, with
natural-language clues, grouped into small, medium, large and XL by search space. We fixed a split in advance, 100
puzzles for tuning and 200 for test (4 and 8 per size).

\section{Method}\label{sec:method}

\begin{table*}[t]
\centering
\small
\begin{tabular}{@{}lccccccrr@{}}
\toprule
 & \multicolumn{5}{c}{Puzzles solved} & Cells & Calls / & Paired test \\
\cmidrule(lr){2-6}
Method & Easy & Medium & Hard & All & 95\% CI & correct & puzzle & vs.\ 15/60 \\
 & (20) & (20) & (20) & (60) & (\%) & (\%) & & (McNemar) \\
\midrule
\multicolumn{9}{@{}l}{\textit{4B generative model writing its reasoning (Qwen3-4B; the decision model is built on Qwen3.5-4B)}} \\
Direct answer (FP16) & 0 & 0 & 0 & 0/60 & 0--6 & 21.9 & 1 & -- \\
Thinking, 16k budget (AWQ 4-bit) & 0 & 0 & 0 & 0/60 & 0--6 & 31.4 & 1 & $\xiPBestQThink$ \\
\midrule
\multicolumn{9}{@{}l}{\textit{Decision model, 4B, frozen: no generation, no task training (ours)}} \\
One-shot, text grid & 0 & 0 & 0 & 0/60 & 0--6 & 25.8 & 50 & -- \\
\quad + unit lists + calibration & 0 & 0 & 0 & 0/60 & 0--6 & 42.7 & 50 & $\xiPBestOneshot$ \\
\quad + confidence-ordered decoding & 10 & 0 & 0 & 10/60 & 9--28 & 58.7 & 945 & $\xiPBestMargin$ \\
\quad + prompt ensemble + self-verification & 12 & 3 & 0 & \textbf{15/60} & 16--37 & 61.6 & 2{,}256 & reference \\
\midrule
\multicolumn{9}{@{}l}{\textit{Diagnostic: same frozen backbone + supervised readout heads (35.9k trained parameters, labels from training-split solutions)}} \\
Heads replace the native readout & 19 & 2 & 1 & 22/60 & 26--49 & 64.7 & 959 & -- \\
\quad + self-verification & 20 & 2 & 1 & 23/60 & 27--51 & 65.8 & 1{,}114 & -- \\
\bottomrule
\end{tabular}

\caption{\textbf{Held-out NoGen-CSP 9$\times$9 test} (60 puzzles, 20 per level). Indented rows add one ingredient.
Solve intervals are 95\% Wilson; the last column is an exact McNemar test on per-puzzle solves against the 15/60 row
(--: not tested). Calls: decision-model queries per puzzle, or one generation for Qwen3-4B. Thinking used a 16k
budget, budget forcing and 4-bit weights so that long chains could be batched on the T4.}
\label{tab:main}
\end{table*}

\begin{figure}[t]
\small
\begin{verbatim}
Sudoku puzzle (9x9). Fill each empty cell
with a digit 1-9 so that every row, every
column and every 3x3 box contains each
digit exactly once.

    c1 c2 c3 | c4 c5 c6 | c7 c8 c9
r1   .  .  . |  .  .  . |  .  .  .
r2   .  1  . |  .  .  . |  .  .  4
r3   ?  .  3 |  .  .  8 |  2  1  6
    ...
The cell marked ? is row 3, column 1.
Row 3 already contains: [1, 2, 3, 6, 8]
Column 1 already contains: [8, 9]
Its box already contains: [1, 3]
Which digit belongs in the cell marked ?
(row 3, column 1)?
\end{verbatim}
\caption{\textbf{One cell query} for the puzzle of Fig.~\ref{fig:teaser} in the first round (grid rows r4--r9
omitted, line breaks added). The three \emph{already contains} lines are the unit lists; the model answers with a
distribution over the nine digits.}
\label{fig:prompt}
\end{figure}

\para{Posing the question and removing the prior.} For each empty cell the state (Fig.~\ref{fig:prompt}) contains the rules in one sentence,
the board as a labelled text grid with the target cell marked \texttt{?}, and one line per unit restating which digits
it already contains, e.g.\ ``Row 3 already contains: [1, 4, 9]''. These lines repeat what is visible in the grid; they
never say which digits are \emph{possible}. The question is a 9-way choice, ``Which digit belongs in the cell marked
?''. The model has a strong label prior: on the starting boards of the test set its raw argmax is digit
\vnineRawTop{} for \vnineRawTopShare\% of \vnineCells{} cells (Fig.~\ref{fig:mechanism}a). Following contextual and
batch calibration~\citep{zhao2021calibrate,zhou2024batch}, we divide each distribution by the mean distribution over
all queries of the current solve, $\tilde p(d\mid g,c)\propto p(d\mid g,c)/\bar p_t(d)$, and renormalise. The prior is
accumulated over the whole solve so that it stays stable as fewer cells remain, and it needs no labels and no extra
queries.

\para{Confidence-ordered decoding and self-verification.} Each round queries every empty cell on the current board and
locks every cell whose calibrated top-two margin $\tilde p_{(1)}-\tilde p_{(2)}$ is at least $\tau$, or the single most
confident cell if none qualifies. Locked answers become givens and the loop repeats until the board is full. Margin
ordering is the best rule for masked diffusion on Sudoku~\citep{kim2025train}, and we selected it, with $\tau=0.8$, on
dev. A prompt ensemble averages log-probabilities over two board formats. After decoding, the same model checks its own
board. For every unit it answers a yes/no question, ``Does this row contain a digit more than once?'', and for each
flagged unit a 9-way question, ``Which digit appears more than once?''. Only model-filled cells of that unit holding
that digit are erased, they are down-weighted on refill, and decoding resumes. Across rounds we return the board with
the fewest model-flagged units.

\para{Readout heads (diagnostic).} To test what the frozen backbone \emph{represents}, as opposed to what it reports,
we train two small heads on the hidden state at the question marker, the same vector the native readout consumes. A
\emph{digit head} predicts the cell's digit and a \emph{forced head} predicts whether the cell has exactly one legal
digit. Each is a LayerNorm followed by an affine map (\xiHeadParams{} trainable parameters in total). They are trained
on \probeNTrain{} states from positions of \emph{train}-split puzzles, partially revealed from their solutions, so this
variant is supervised and we report it separately. At solve time the forced head replaces the margin as the lock score
(lock if $\ge0.98$, chosen on dev), the backbone stays frozen, and no rule code runs.

\section{Results on Sudoku}\label{sec:sudoku}

Table~\ref{tab:main} gives the held-out results (puzzle by puzzle in Appendix~\ref{app:outcomes}). A single pass over the board solves no
puzzle, even with unit lists and calibration, although cell accuracy rises from \benchBaseAllAcc\% to
\benchOneDbAllAcc\%. Only confidence-ordered decoding produces solved puzzles: it solves
\benchMargEasySolved{} easy puzzles, and adding the prompt ensemble and self-verification raises the total to
\benchBestAllSolved, including \benchBestMediumSolved{} medium (vs.\ one-shot, \xiPBestOneshot; the step from 10 to 15 is
not significant, \xiPBestMargin). Replacing the native readout by the two supervised heads on the same frozen backbone,
again with self-verification, solves \benchProbeLinVEasySolved{} easy puzzles with half as many queries
(\benchProbeLinVAllSolved{} vs.\ \benchBestAllSolved, \xiPHeadsBest, uncorrected). No configuration reliably solves hard
puzzles (\benchProbeLinVHardSolved{} at best), a limit we explain in \S\ref{sec:why}.

\begin{table}[tb]
\centering
\small
\setlength{\tabcolsep}{4pt}
\begin{tabular}{@{}lrrrr@{}}
\toprule
 & & Prompt & Generated & Time per \\
Method & Solved & tokens & tokens & puzzle \\
\midrule
Qwen3-4B, direct & 0/60 & 0.2k & 1.9k & 23 s \\
Qwen3-4B, thinking & 0/60 & 0.2k & 16.5k & 15 min \\
Ours & 15/60 & \xiTokOurs & 0 & 11 min \\
Ours + heads & 23/60 & $\approx$\xiTokHeads$^\ast$ & 0 & 5 min \\
\bottomrule
\end{tabular}

\caption{\textbf{Compute on Sudoku} (mean per test puzzle, one T4). Decision-model prompt tokens are measured from
logged requests. Times are wall-clock per puzzle, amortised over batched work. $^\ast$Cell prompts of the heads run
were not logged; we use the measured \xiTokPerQuery{} tokens per query of the same format, plus measured verification
tokens.}
\label{tab:compute}
\end{table}

\para{Comparison with a 4B generative model.} Qwen3-4B solves none of the 60
puzzles, either answering directly or thinking first (vs.\ our \benchBestAllSolved, \xiPBestQThink). Because the
decision model is built on Qwen3.5-4B, the two models match in size but not in weights. In thinking mode only
\genQwenThinkNatural{} of its chains finish within the 16k-token budget (mean \genQwenThinkGen{} generated tokens), and
only \genQwenThinkGivens{} of its final grids keep all the clues. The budget does not explain everything, however: when
answering directly, \genQwenDirectNatural{} responses finish within the limit and none is correct. Which method is
cheaper depends on the measure (Table~\ref{tab:compute}). Our procedure reads far more tokens,
\xiTokHeads--\xiTokOurs{} prompt tokens per puzzle against 0.2k prompt and \genQwenThinkGen{} generated tokens for one
thinking chain, but it generates none. Prompt tokens are processed in parallel and generated tokens one at a time, so
on the same T4 the wall-clock cost per puzzle is similar or lower, 5--11 minutes against \genQwenThinkMin, with both
methods batched (our queries within a puzzle, Qwen's chains across puzzles).

\begin{table*}[t]
\centering
\small
\setlength{\tabcolsep}{4pt}
\begin{minipage}[t]{0.475\textwidth}\vspace{0pt}
\begin{tabular}{@{}lcccr@{}}
\toprule
Test subset & Solved & Cells & 95\% CI & $\Delta$ cells \\
(first 5 per level) & (15) & (\%) & (\%) & (pp) \\
\midrule
Full method (Tab.~\ref{tab:main}) & 5/15 & 65.7 & 51.8--80.8 & -- \\
$-$ conf.-ordered decoding & 0/15 & 38.2 & 32.3--44.1 & $-$27.5 \\
$-$ unit lists & 0/15 & 44.7 & 33.8--55.4 & $-$21.0 \\
$-$ calibration & 2/15 & 57.5 & 45.3--70.7 & $-$8.2 \\
$-$ self-verification & 3/15 & 62.2 & 48.1--77.5 & $-$3.6 \\
$-$ prompt ensemble & 3/15 & 65.9 & 53.1--79.1 & +0.1 \\
\bottomrule
\end{tabular}

\end{minipage}\hfill
\begin{minipage}[t]{0.515\textwidth}\vspace{0pt}
\begin{tabular}{@{}ll@{}}
\toprule
Idea (exploratory or dev) & Outcome \\
\midrule
Board as an image & no gain in cell acc., much slower \\
Symmetry test-time augm. & 31.2 vs.\ 34.7\% single-pass acc. \\
Re-ask top-2/3 digits only & small gain, same guesses \\
Mask-predict refinement & \nineRefine\% vs.\ \nineThr\% (oscillates) \\
Erase \emph{all} cells of flagged units & collapses to \nineTabu\% \\
Ask ``is this cell forced?''$^\dagger$ & top cell forced \probeTopPfSep/\probeBoards{} vs.\ \probeTopMargin/\probeBoards{} by margin \\
Ask ``where must $d$ go?''$^\dagger$ & top answer right \unitTopHard{} hard vs.\ \cellTopHard{} \\
\bottomrule
\end{tabular}
\end{minipage}
\caption{\textbf{Ablations and negative results.} Left: ablations on 15 of the 60 test puzzles (first 5 per level),
each removing one ingredient; cell accuracy with a 95\% bootstrap interval over puzzles for each row (intervals
are not tests of the difference) and the change from the full method in percentage points. The full method solves
5/15 on this subset (15/60 on all 60). Right: ideas that did not help, on exploratory or dev ($^\dagger$) puzzles;
single-pass accuracies there are not comparable with Table~\ref{tab:main}.}
\label{tab:ablate}
\end{table*}

\para{Ablations and negative results.} Table~\ref{tab:ablate} (left) removes one ingredient at a time from the full
procedure, on 15 of the 60 test puzzles (the first five per level). Confidence-ordered decoding matters most
($-$27.5 percentage points of cell accuracy, 0/15 solved), followed by the unit lists ($-$21.0, 0/15) and calibration
($-$8.2, 2/15). At this size only the drops for iteration and unit lists are large relative to the intervals, and
self-verification and the prompt ensemble are within noise. Without the unit lists the prompt still contains the same
digits, in the grid and as unit sequences, but the model can no longer use them. The lists name only the digits a
unit has; combining them and taking the complement is left to the model, and they remain the main caveat to the
no-rules claim (\S\ref{sec:setting}). Several more elaborate ideas did not help (right): rendering the board as an
image, averaging over symmetric relabellings, re-asking with a shortlist, and re-asking each filled cell with that
cell masked. Erasing every cell of a flagged unit made accuracy collapse, because it also erased correct digits.
Asking the model in words whether a cell is forced, or where a digit must go in a unit, also ranked cells worse than
its own digit margin; Section~\ref{sec:why} offers an explanation.

\section{Why it works, and where it stops}\label{sec:why}

\begin{figure*}[t]
\centering
\includegraphics[width=\textwidth]{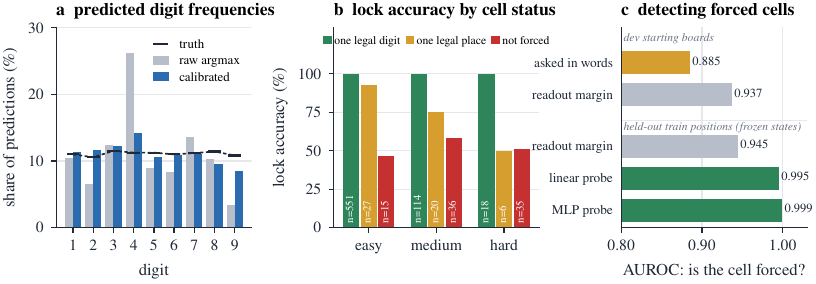}
\caption{\textbf{Decision-level analysis.} \textbf{(a)} Share of each digit among argmax predictions on the test
starting boards, before and after per-solve calibration, against the true frequency. \textbf{(b)} Accuracy of locks
made on a still-correct board, by the cell's status on the board the model was queried on: one legal digit (lookup),
one legal place for a digit, or not forced; bars give n. \textbf{(c)} AUROC for ranking forced cells. The question
asked in words and the digit margin are scored on dev starting boards; the margin and the two readout heads are scored
on held-out positions of training-split puzzles, so the two groups are different populations.}
\label{fig:mechanism}
\end{figure*}

\para{Calibration makes confidence meaningful.} Because of the digit prior (Fig.~\ref{fig:mechanism}a), raw confidence
mostly reflects the label prior. On the four exploratory 9$\times$9 puzzles almost no cell had raw
confidence above 0.7; after calibration \nineHiOk{} of the \nineHiN{} cells above 0.7 were correct. Without
calibration the schedule locks digits the prior favours; in the 15-puzzle ablation, removing calibration lowers cell
accuracy by 8.2 points and solves 2/15 instead of 5/15.

\para{Lookups, not exclusions.} We replayed every test solve of confidence-ordered decoding from its traces and labelled
each lock made on a still-correct board by what was logically true on the board the model was queried on
(Fig.~\ref{fig:mechanism}b). The model filled all \xiLookTotal{} lookup cells correctly. Cells that are not
lookups are far weaker: \xiHiddenCorrect/\xiHiddenTotal{} (\xiHiddenPct\%) for a digit that needs exclusion, with one
legal place in a unit (\xiHiddenHardCorrect/\xiHiddenHardTotal{} on hard puzzles), and \xiOtherCorrect/\xiOtherTotal{}
(\xiOtherPct\%) for unforced cells. Most first errors (\xiFirstErrOther{} of \xiFirstErrAll) were unforced locks, none
was a lookup, and in \xiOtherAvail{} of the \xiOtherTotal{} unforced locks a lookup cell was available elsewhere, so
most failures are ordering errors. On hard puzzles a lookup cell exists at only \xiNakedAvailHard\% of decision
points, so often no safe move is available. Confidence-ordered decoding works because it turns exclusion problems into
lookup problems, filling the board until each remaining answer is visible, and it stalls when no lookup is left. The
same split explains why the model's unit checks are accurate: ``does this unit repeat a digit, and which one?'' is a
lookup. Over the 60 test solves the unit check was right on \xiVerifyRight{} of \xiVerifyChecks{} checks, with
\xiVerifyFN{} missed repeats and \xiVerifyFP{} false alarms, and it named the repeated digit in \xiWhichRight{} of
\xiWhichTotal{} flagged units. Its effect on solves was within noise in the ablation, and repair is limited by the
refill step: on one of two exploratory puzzles, accuracy did not improve over several rounds although every flag was
correct.

\para{Probing for forced cells.} On the dev starting boards, asking the model directly whether exactly one digit can
go in a cell ranks cells with AUROC \vnineAucWords, below its own digit margin on the same boards
(\vnineAucMarginDev). On held-out positions from training-split puzzles, a linear head on the frozen hidden states
reaches \probeLinearForcedAuc{} where the readout margin reaches \probeBaseForcedAuc, and a two-layer head
\probeMlpForcedAuc{} (Fig.~\ref{fig:mechanism}c). We did not run a control probe on input-token features; since
forcedness is a function of the restated unit contents, the heads may read it largely from those tokens. Reading it
out fixes the ordering error on puzzles that lookups alone can finish: with the forced head as lock score the solver
goes from \benchBestEasySolved{} to \benchProbeLinVEasySolved{} easy puzzles (Table~\ref{tab:main}). It does not fix
exclusions, since digit accuracy on hard positions rises only from \probeBaseDigitHard\% to \probeLinearDigitHard\%
with the linear head (\probeMlpDigitHard\% with the two-layer head). Two observations from training the heads: first,
the lock score must target cells where the digit head is reliable; a broader ``determined'' label that also included
hidden singles solved \probeDevVzeroSolved{} dev puzzles despite better validation metrics. Second, precision among
the highest-scoring cells matters more than AUROC: at threshold 0.5 a few locks are wrong, which over a full board
likely causes at least one error, so we lock only above 0.98, where every validation cell is forced.

\section{A second task: when does writing it out win?}\label{sec:zebra}

ZebraLogic~\citep{lin2025zebralogic} puzzles have $N$ houses, $M$ attributes and natural-language clues such as ``The tea
drinker is directly left of the cat owner'', and the answer is the full $N\times M$ assignment. We applied the procedure
\emph{unchanged}. Each undecided cell becomes a choice over its attribute's values, the state is the puzzle text
followed by the current partial table and a line listing the values already placed, and calibration and
confidence-ordered decoding are as before ($\tau=0.8$ as on Sudoku, slightly better than $\tau=0.5$ on the 100 dev
puzzles, \xiZDevEight{} vs.\ \xiZDevFive{} solved). The decision model's training mixture includes
tasksource~\citep{sileo2024tasksource}. Scanning its text files shows no ZebraLogic data, only BIG-bench's
smaller \texttt{logic\_grid\_puzzle}, so the model has seen the genre but not these puzzles. Qwen3-4B's training data is
not public; ZebraLogic is public since 2024.

\begin{table}[t]
\centering
\small
\setlength{\tabcolsep}{4pt}
\begin{tabular}{@{}lcccccc@{}}
\toprule
Method & S & M & L & XL & All & Cells (\%) \\
\midrule
\multicolumn{7}{@{}l}{\textit{All 200 test puzzles (64 / 56 / 40 / 40 per size)}} \\
Ours, one-shot & 24 & 0 & 0 & 0 & 24 & 46.7 \\
\quad + placed-values line + cal. & 27 & 0 & 0 & 0 & 27 & 48.6 \\
\quad + conf.-ordered decoding & 45 & 15 & 1 & 0 & 61 & 55.4 \\
Qwen3-4B, direct & 47 & 16 & 3 & 0 & 66 & 50.2 \\
\midrule
\multicolumn{7}{@{}l}{\textit{Matched 50$^\dagger$ (16 / 14 / 10 / 10 per size)}} \\
Ours, one-shot & 7 & 0 & 0 & 0 & 7 & \\
\quad + placed-values line + cal. & 7 & 0 & 0 & 0 & 7 & \\
\quad + conf.-ordered decoding & 13 & 2 & 0 & 0 & 15 & \\
Qwen3-4B, direct & 12 & 5 & 1 & 0 & 18 & \\
Qwen3-4B, thinking & 14 & 12 & 5 & 2 & 33 & \\
\bottomrule
\end{tabular}

\caption{\textbf{ZebraLogic test} (puzzles solved; size buckets of \citet{lin2025zebralogic}). $^\dagger$Thinking was
run on 50 of the 200 puzzles (2 per size); the lower block compares all methods on those 50. Placed-values line: the state line listing the values already
placed; cal.: calibration. Exact McNemar:
confidence-ordered decoding vs.\ calibrated one-shot \xiPZOursOneshot; Qwen3-4B direct vs.\ ours \xiPZDirectOurs;
thinking vs.\ ours on the 50 \xiPZThinkOurs.}
\label{tab:zebra}
\end{table}

\begin{figure}[t]
\centering
\includegraphics[width=\columnwidth]{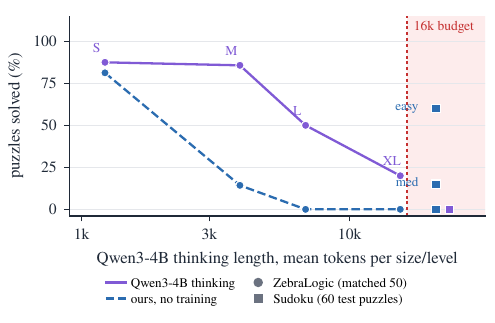}
\caption{\textbf{Solve rate against Qwen3-4B's reasoning length.} x: mean generated tokens of Qwen3-4B thinking per
ZebraLogic size (circles, matched 50); Sudoku levels (squares, 60 puzzles) are drawn just past the budget, since
\xiQThinkCut{} of 60 chains reach it. Both curves use Qwen's length as the x-coordinate; our procedure generates no
tokens. Thinking solves most puzzles while its chains are short and fails as they approach the budget; with two tasks
and one budget we treat this as a hypothesis.}
\label{fig:length}
\end{figure}

On the 200 test puzzles, confidence-ordered decoding more than doubles the calibrated one-shot baseline
(\ZOneDbSolved{} $\rightarrow$ \ZOursSolved; Table~\ref{tab:zebra}), including \ZOursMedium{} medium puzzles where
one-shot solves none. As on Sudoku, the largest instances stay out of reach (\ZOursLarge{} large, \ZOursXl{} XL). On
this task, however, the generative model performs as well or better. Qwen3-4B answering directly roughly ties
(\ZQDirectSolved), and with thinking, run on 50 test puzzles (2 per size) for cost, it solves \ZQThinkMatched{}
against \ZOursMatched{} for our procedure, including \ZQThinkLarge{} large and \ZQThinkXl{} XL puzzles, none of which
another method solves. One plausible explanation is reasoning length, and Fig.~\ref{fig:length} plots both tasks
against it. Qwen's chains on ZebraLogic are short, growing from \ZQThinkGenSmall{} tokens on small puzzles to
\ZQThinkGenMedium{} on medium and \ZQThinkGenLarge{} on large ones. They reach the budget only on XL puzzles
(\ZQThinkCutXl{} cut off), which is also where thinking begins to fail. On Sudoku, \xiQThinkCut{} of 60 chains hit the
16k budget. Our reading is that when a puzzle needs only a short chain of verbal inference, a model that can write
that chain does better, whereas long, repetitive bookkeeping, with dozens of cells each checked against the same
units, breaks down when generated token by token. Iterated judgments written back into the state split the same
bookkeeping into many short, independent decisions. Since we tested two tasks, one generative model and one budget,
this remains a hypothesis; we have not established a causal link.

\section{Discussion and related work}\label{sec:discussion}

\para{Lessons for reasoning with non-generative models.}
\textbf{(1) Ask small, local questions.} Ask about one cell at a time, with one choice, and restate the relevant
group contents (removing the unit lists cost 21.0 points of cell accuracy in the 15-puzzle ablation). Global or
abstract questions (``where must $d$ go?'', ``is this cell forced?'') did worse.
\textbf{(2) Remove the label prior before trusting confidence.} Per-solve calibration needs no labels or extra
queries, and confidence-ordered locking relies on it (8.2 points of cell accuracy in the ablation).
\textbf{(3) Iterate and write answers back} (27.5 points in the ablation; one-shot solved no 9$\times$9 test puzzle).
\textbf{(4) Verify with lookup questions instead of re-guessing.} ``Does this unit repeat a digit, and which one?'' was
right on \xiVerifyRight{} of \xiVerifyChecks{} test unit checks; detection was accurate, but its effect on solves was
within noise in the ablation. Erasing whole units or re-asking masked cells makes
things worse.
\textbf{(5) Optimise precision at the top.} Over a full board of locks, even a small error rate per lock makes at
least one wrong lock likely. Thresholds and lock scores should target cells the model is almost never wrong about.
\textbf{(6) Probe before prompting harder.} Forcedness was decodable from the model's states by a linear head (AUROC
\probeLinearForcedAuc) although prompting for it did worse, and a linear readout on frozen states was the cheapest
fix.

\begin{table}[t]
\centering
\small
\begin{tabularx}{\linewidth}{@{}>{\raggedright\arraybackslash}p{1.45cm}>{\raggedright\arraybackslash}X>{\raggedright\arraybackslash}X@{}}
\toprule
 & Masked diffusion & Decision model + ours \\
\midrule
Training & Denoising, on Sudoku & Generic decision data; frozen \\
Unmasking order & Fixed, random or by margin~\citep{kim2025train} & By calibrated margin \\
Calibration & Implicit in training & Per-solve prior division \\
Repair & Remasking~\citep{wang2025remdm} & Model-named digit erased \\
\bottomrule
\end{tabularx}

\caption{\textbf{Masked diffusion and our procedure, component by component.}}
\label{tab:diffusion}
\end{table}

\para{Masked diffusion without diffusion training.} Our procedure is an adaptive unmasking sampler
(Table~\ref{tab:diffusion}). Masked diffusion models~\citep{austin2021d3pm,sahoo2024mdlm,nie2025llada},
MaskGIT~\citep{chang2022maskgit} and Mask-Predict~\citep{ghazvininejad2019mask} generate by iteratively committing
confident positions. On Sudoku the unmasking order matters a great deal: adaptive margin-based unmasking lifts a
masked diffusion model from under 7\% to about 90\% solved~\citep{kim2025train}, and diffusion beats autoregressive
models trained on the same data~\citep{ye2025beyond}. These numbers come from different puzzle sets and training
regimes and are not directly comparable with ours. The two settings differ in two ways. A masked diffusion model is
trained on the task distribution, while the decision model is not, so its distributions carry a strong prior that
must be removed before confidence can order anything: calibration plays the role that task training plays for the
diffusion model. And the decision model answers one position per query and only over options we provide, which costs
one query per cell per round instead of one forward pass, but lets the caller restrict and phrase the options freely.
This suggests that the inference procedure, as well as the training objective, contributes to the benefit of
adaptive-order decoding.

\para{Related work.} Neuro-symbolic systems built on language models usually give constraint reasoning to a symbolic
engine, translating the problem into a program or formal specification for an interpreter, SAT solver or
prover~\citep{gao2023pal,pan2023logiclm,ye2023satlm,olausson2023linc}, or checking each proposal with an external
verifier~\citep{kambhampati2024llmmodulo}. Such pipelines are the practical choice when correctness matters. We remove
the engine on purpose, to measure how much constraint knowledge the frozen model itself carries, and our traces suggest
how the work could be divided in a hybrid: lookups and unit-level duplicate checks (given the restated unit lists) can
be left to the model, while exclusions, on which it was unreliable, would go to a solver. Neural constraint
solvers~\citep{palm2018rrn,wang2019satnet} also work without explicit rules but are trained on the task, and reasoning
by generation composes written chains, trees or
critiques~\citep{wei2022cot,wang2023selfconsistency,yao2023tot,madaan2023selfrefine}; we use neither. Our per-solve
prior is a within-solve form of contextual and batch calibration~\citep{zhao2021calibrate,zhou2024batch}. Reading
forcedness from hidden states is consistent with probing studies of latent knowledge and board
state~\citep{burns2023discovering,li2023emergent}, although our heads may read it from the unit-list tokens.

\para{Limitations.} We study one decision model (4B) and two puzzle families. Twenty test puzzles per level give wide
intervals, so differences of one or two solves are noise; only the paired comparisons we mark as significant should be
read as effects, and the ablation uses 15 puzzles. The generative baseline, Qwen3-4B, is not the decision model's
Qwen3.5-4B backbone, and it is matched on wall-clock rather than FLOPs: Qwen's recommended 32k budget and best-of-$N$
sampling need larger hardware, thinking ran with 4-bit weights while direct answers used FP16, and thinking on
ZebraLogic covers 50 of the 200 test puzzles. We did not drive a generative model's next-token digit distribution with
the same loop, so we cannot attribute the gain to the decision-model interface rather than to the procedure. The unit
lists are presentation rather than constraint logic, but they carry much of the gain. The calibration counts and the
right half of Table~\ref{tab:ablate} use small exploratory or dev sets.

\section{Conclusion}

A frozen decision model that generates no text solved \benchBestAllSolved{} held-out Sudoku puzzles when a symbolic
controller asked it single-cell questions, removed its label prior and locked its most confident answers. The
controller never checked a constraint, but it restated each unit's contents, and the model made no errors on lookups,
cells whose digit can be read off these lists. Within this protocol, multi-step constraint solving can be assembled from
single-pass judgments on puzzles where each step reduces to such a lookup. The procedure stalled when no lookup was
available, as was often the case on hard puzzles. A supervised head reads forcedness from the frozen hidden states,
possibly from the list tokens. Qwen3-4B under a 16k-token budget solved no Sudoku puzzle, but on ZebraLogic, where its
reasoning chains are short, it solved more puzzles than our procedure. We will release the data, traces, heads and code.

\bibliography{references_v13}

\begin{thebibliography}{31}
\providecommand{\natexlab}[1]{#1}

\bibitem[{Austin et~al.(2021)Austin, Johnson, Ho, Tarlow, and van~den
  Berg}]{austin2021d3pm}
Austin, J.; Johnson, D.~D.; Ho, J.; Tarlow, D.; and van~den Berg, R. 2021.
\newblock Structured Denoising Diffusion Models in Discrete State-Spaces.
\newblock In \emph{Advances in Neural Information Processing Systems
  (NeurIPS)}.

\bibitem[{Booch et~al.(2021)Booch, Fabiano, Horesh, Kate, Lenchner, Linck,
  Loreggia, Murugesan, Mattei, Rossi, and Srivastava}]{booch2021thinking}
Booch, G.; Fabiano, F.; Horesh, L.; Kate, K.; Lenchner, J.; Linck, N.;
  Loreggia, A.; Murugesan, K.; Mattei, N.; Rossi, F.; and Srivastava, B. 2021.
\newblock Thinking Fast and Slow in {AI}.
\newblock In \emph{Proceedings of the AAAI Conference on Artificial
  Intelligence}, volume~35, 15042--15046.

\bibitem[{Burns et~al.(2023)Burns, Ye, Klein, and
  Steinhardt}]{burns2023discovering}
Burns, C.; Ye, H.; Klein, D.; and Steinhardt, J. 2023.
\newblock Discovering Latent Knowledge in Language Models Without Supervision.
\newblock In \emph{International Conference on Learning Representations
  (ICLR)}.

\bibitem[{Chang et~al.(2022)Chang, Zhang, Jiang, Liu, and
  Freeman}]{chang2022maskgit}
Chang, H.; Zhang, H.; Jiang, L.; Liu, C.; and Freeman, W.~T. 2022.
\newblock MaskGIT: Masked Generative Image Transformer.
\newblock In \emph{IEEE/CVF Conference on Computer Vision and Pattern
  Recognition (CVPR)}.

\bibitem[{Gao et~al.(2023)Gao, Madaan, Zhou, Alon, Liu, Yang, Callan, and
  Neubig}]{gao2023pal}
Gao, L.; Madaan, A.; Zhou, S.; Alon, U.; Liu, P.; Yang, Y.; Callan, J.; and
  Neubig, G. 2023.
\newblock {PAL}: Program-aided Language Models.
\newblock In \emph{International Conference on Machine Learning (ICML)},
  10764--10799.

\bibitem[{Ghazvininejad et~al.(2019)Ghazvininejad, Levy, Liu, and
  Zettlemoyer}]{ghazvininejad2019mask}
Ghazvininejad, M.; Levy, O.; Liu, Y.; and Zettlemoyer, L. 2019.
\newblock Mask-Predict: Parallel Decoding of Conditional Masked Language
  Models.
\newblock In \emph{Conference on Empirical Methods in Natural Language
  Processing (EMNLP-IJCNLP)}.

\bibitem[{Guo et~al.(2017)Guo, Pleiss, Sun, and
  Weinberger}]{guo2017calibration}
Guo, C.; Pleiss, G.; Sun, Y.; and Weinberger, K.~Q. 2017.
\newblock On Calibration of Modern Neural Networks.
\newblock In \emph{International Conference on Machine Learning (ICML)}.

\bibitem[{Kambhampati et~al.(2024)Kambhampati, Valmeekam, Guan, Verma, Stechly,
  Bhambri, Saldyt, and Murthy}]{kambhampati2024llmmodulo}
Kambhampati, S.; Valmeekam, K.; Guan, L.; Verma, M.; Stechly, K.; Bhambri, S.;
  Saldyt, L.~P.; and Murthy, A.~B. 2024.
\newblock Position: {LLMs} Can't Plan, But Can Help Planning in {LLM-Modulo}
  Frameworks.
\newblock In \emph{International Conference on Machine Learning (ICML)}.

\bibitem[{Kim et~al.(2025)Kim, Shah, Kontonis, Kakade, and Chen}]{kim2025train}
Kim, J.; Shah, K.; Kontonis, V.; Kakade, S.~M.; and Chen, S. 2025.
\newblock Train for the Worst, Plan for the Best: Understanding Token Ordering
  in Masked Diffusions.
\newblock In \emph{International Conference on Machine Learning (ICML)},
  30749--30768.

\bibitem[{Li et~al.(2023)Li, Hopkins, Bau, Vi{\'e}gas, Pfister, and
  Wattenberg}]{li2023emergent}
Li, K.; Hopkins, A.~K.; Bau, D.; Vi{\'e}gas, F.; Pfister, H.; and Wattenberg,
  M. 2023.
\newblock Emergent World Representations: Exploring a Sequence Model Trained on
  a Synthetic Task.
\newblock In \emph{International Conference on Learning Representations
  (ICLR)}.

\bibitem[{Lin et~al.(2025)Lin, Le~Bras, Richardson, Sabharwal, Poovendran,
  Clark, and Choi}]{lin2025zebralogic}
Lin, B.~Y.; Le~Bras, R.; Richardson, K.; Sabharwal, A.; Poovendran, R.; Clark,
  P.; and Choi, Y. 2025.
\newblock {ZebraLogic}: On the Scaling Limits of {LLMs} for Logical Reasoning.
\newblock In \emph{International Conference on Machine Learning (ICML)},
  37889--37905.

\bibitem[{Long(2023)}]{long2023tot}
Long, J. 2023.
\newblock Large Language Model Guided Tree-of-Thought.
\newblock \emph{arXiv preprint arXiv:2305.08291}.

\bibitem[{Madaan et~al.(2023)Madaan, Tandon, Gupta, Hallinan, Gao, Wiegreffe,
  Alon, Dziri, Prabhumoye, Yang et~al.}]{madaan2023selfrefine}
Madaan, A.; Tandon, N.; Gupta, P.; Hallinan, S.; Gao, L.; Wiegreffe, S.; Alon,
  U.; Dziri, N.; Prabhumoye, S.; Yang, Y.; et~al. 2023.
\newblock Self-Refine: Iterative Refinement with Self-Feedback.
\newblock In \emph{Advances in Neural Information Processing Systems
  (NeurIPS)}.

\bibitem[{Nie et~al.(2025)Nie, Zhu, You, Zhang, Ou, Hu, Zhou, Lin, Wen, and
  Li}]{nie2025llada}
Nie, S.; Zhu, F.; You, Z.; Zhang, X.; Ou, J.; Hu, J.; Zhou, J.; Lin, Y.; Wen,
  J.-R.; and Li, C. 2025.
\newblock Large Language Diffusion Models.
\newblock In \emph{Advances in Neural Information Processing Systems
  (NeurIPS)}.

\bibitem[{Olausson et~al.(2023)Olausson, Gu, Lipkin, Zhang, Solar-Lezama,
  Tenenbaum, and Levy}]{olausson2023linc}
Olausson, T.~X.; Gu, A.; Lipkin, B.; Zhang, C.~E.; Solar-Lezama, A.; Tenenbaum,
  J.~B.; and Levy, R. 2023.
\newblock {LINC}: A Neurosymbolic Approach for Logical Reasoning by Combining
  Language Models with First-Order Logic Provers.
\newblock In \emph{Conference on Empirical Methods in Natural Language
  Processing (EMNLP)}, 5153--5176.

\bibitem[{Palm, Paquet, and Winther(2018)}]{palm2018rrn}
Palm, R.~B.; Paquet, U.; and Winther, O. 2018.
\newblock Recurrent Relational Networks.
\newblock In \emph{Advances in Neural Information Processing Systems
  (NeurIPS)}.

\bibitem[{Pan et~al.(2023)Pan, Albalak, Wang, and Wang}]{pan2023logiclm}
Pan, L.; Albalak, A.; Wang, X.; and Wang, W.~Y. 2023.
\newblock {Logic-LM}: Empowering Large Language Models with Symbolic Solvers
  for Faithful Logical Reasoning.
\newblock In \emph{Findings of the Association for Computational Linguistics:
  EMNLP 2023}, 3806--3824.

\bibitem[{{Perplexity AI}(2026)}]{perplexity2026decider}
{Perplexity AI}. 2026.
\newblock pplx-decider-flash-v1.2.
\newblock Hugging Face model card,
  \url{https://huggingface.co/perplexity-ai/pplx-decider-flash-v1.2}.

\bibitem[{Sahoo et~al.(2024)Sahoo, Arriola, Schiff, Gokaslan, Marroquin, Chiu,
  Rush, and Kuleshov}]{sahoo2024mdlm}
Sahoo, S.~S.; Arriola, M.; Schiff, Y.; Gokaslan, A.; Marroquin, E.; Chiu,
  J.~T.; Rush, A.; and Kuleshov, V. 2024.
\newblock Simple and Effective Masked Diffusion Language Models.
\newblock In \emph{Advances in Neural Information Processing Systems
  (NeurIPS)}.

\bibitem[{Sileo(2024)}]{sileo2024tasksource}
Sileo, D. 2024.
\newblock tasksource: A Large Collection of {NLP} tasks with a Structured
  Dataset Preprocessing Framework.
\newblock In \emph{Proceedings of the 2024 Joint International Conference on
  Computational Linguistics, Language Resources and Evaluation (LREC-COLING
  2024)}, 15655--15684.

\bibitem[{Wang et~al.(2025)Wang, Schiff, Sahoo, and Kuleshov}]{wang2025remdm}
Wang, G.; Schiff, Y.; Sahoo, S.~S.; and Kuleshov, V. 2025.
\newblock Remasking Discrete Diffusion Models with Inference-Time Scaling.
\newblock In \emph{Advances in Neural Information Processing Systems
  (NeurIPS)}.

\bibitem[{Wang et~al.(2019)Wang, Donti, Wilder, and Kolter}]{wang2019satnet}
Wang, P.-W.; Donti, P.; Wilder, B.; and Kolter, Z. 2019.
\newblock SATNet: Bridging Deep Learning and Logical Reasoning Using a
  Differentiable Satisfiability Solver.
\newblock In \emph{International Conference on Machine Learning (ICML)}.

\bibitem[{Wang et~al.(2023)Wang, Wei, Schuurmans, Le, Chi, Narang, Chowdhery,
  and Zhou}]{wang2023selfconsistency}
Wang, X.; Wei, J.; Schuurmans, D.; Le, Q.; Chi, E.; Narang, S.; Chowdhery, A.;
  and Zhou, D. 2023.
\newblock Self-Consistency Improves Chain of Thought Reasoning in Language
  Models.
\newblock In \emph{International Conference on Learning Representations
  (ICLR)}.

\bibitem[{Wei et~al.(2022)Wei, Wang, Schuurmans, Bosma, Ichter, Xia, Chi, Le,
  and Zhou}]{wei2022cot}
Wei, J.; Wang, X.; Schuurmans, D.; Bosma, M.; Ichter, B.; Xia, F.; Chi, E.; Le,
  Q.; and Zhou, D. 2022.
\newblock Chain-of-Thought Prompting Elicits Reasoning in Large Language
  Models.
\newblock In \emph{Advances in Neural Information Processing Systems
  (NeurIPS)}.

\bibitem[{Weng et~al.(2023)Weng, Zhu, Xia, Li, He, Liu, Sun, Liu, and
  Zhao}]{weng2023selfverification}
Weng, Y.; Zhu, M.; Xia, F.; Li, B.; He, S.; Liu, S.; Sun, B.; Liu, K.; and
  Zhao, J. 2023.
\newblock Large Language Models are Better Reasoners with Self-Verification.
\newblock In \emph{Findings of the Association for Computational Linguistics:
  EMNLP}.

\bibitem[{Yang et~al.(2025)Yang, Li, Yang, Zhang, Hui, Zheng, Yu
  et~al.}]{yang2025qwen3}
Yang, A.; Li, A.; Yang, B.; Zhang, B.; Hui, B.; Zheng, B.; Yu, B.; et~al. 2025.
\newblock {Qwen3} Technical Report.
\newblock \emph{arXiv preprint arXiv:2505.09388}.

\bibitem[{Yao et~al.(2023)Yao, Yu, Zhao, Shafran, Griffiths, Cao, and
  Narasimhan}]{yao2023tot}
Yao, S.; Yu, D.; Zhao, J.; Shafran, I.; Griffiths, T.~L.; Cao, Y.; and
  Narasimhan, K. 2023.
\newblock Tree of Thoughts: Deliberate Problem Solving with Large Language
  Models.
\newblock In \emph{Advances in Neural Information Processing Systems
  (NeurIPS)}.

\bibitem[{Ye et~al.(2025)Ye, Gao, Gong, Zheng, Jiang, Li, and
  Kong}]{ye2025beyond}
Ye, J.; Gao, J.; Gong, S.; Zheng, L.; Jiang, X.; Li, Z.; and Kong, L. 2025.
\newblock Beyond Autoregression: Discrete Diffusion for Complex Reasoning and
  Planning.
\newblock In \emph{International Conference on Learning Representations
  (ICLR)}.

\bibitem[{Ye et~al.(2023)Ye, Chen, Dillig, and Durrett}]{ye2023satlm}
Ye, X.; Chen, Q.; Dillig, I.; and Durrett, G. 2023.
\newblock {SatLM}: Satisfiability-Aided Language Models Using Declarative
  Prompting.
\newblock In \emph{Advances in Neural Information Processing Systems
  (NeurIPS)}.

\bibitem[{Zhao et~al.(2021)Zhao, Wallace, Feng, Klein, and
  Singh}]{zhao2021calibrate}
Zhao, Z.; Wallace, E.; Feng, S.; Klein, D.; and Singh, S. 2021.
\newblock Calibrate Before Use: Improving Few-Shot Performance of Language
  Models.
\newblock In \emph{International Conference on Machine Learning (ICML)}.

\bibitem[{Zhou et~al.(2024)Zhou, Wan, Proleev, Mincu, Chen, Heller, and
  Roy}]{zhou2024batch}
Zhou, H.; Wan, X.; Proleev, L.; Mincu, D.; Chen, J.; Heller, K.; and Roy, S.
  2024.
\newblock Batch Calibration: Rethinking Calibration for In-Context Learning and
  Prompt Engineering.
\newblock In \emph{International Conference on Learning Representations
  (ICLR)}.

\end{thebibliography}

\clearpage
\appendix

\begin{figure*}[p]
\centering
\includegraphics[width=\textwidth]{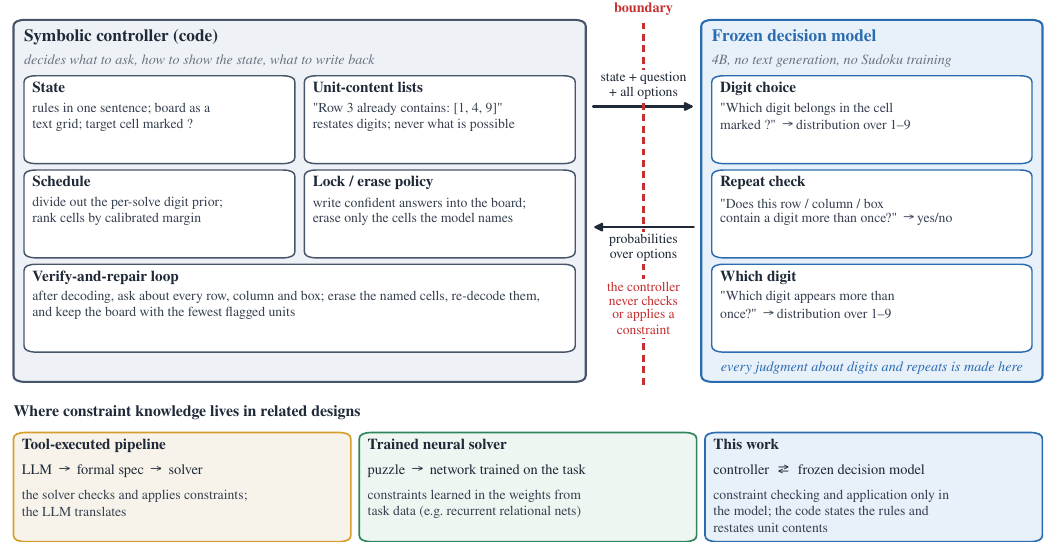}
\caption{\textbf{Division of labour.} Top left: the symbolic controller (code). Top right: the frozen decision model,
which answers every question about digits and repeats. Dashed red line: the code never checks or applies a constraint.
Bottom: where constraint checking sits in tool-executed pipelines, in trained neural solvers, and in this work.}
\label{fig:architecture}

\bigskip

\includegraphics[width=\textwidth]{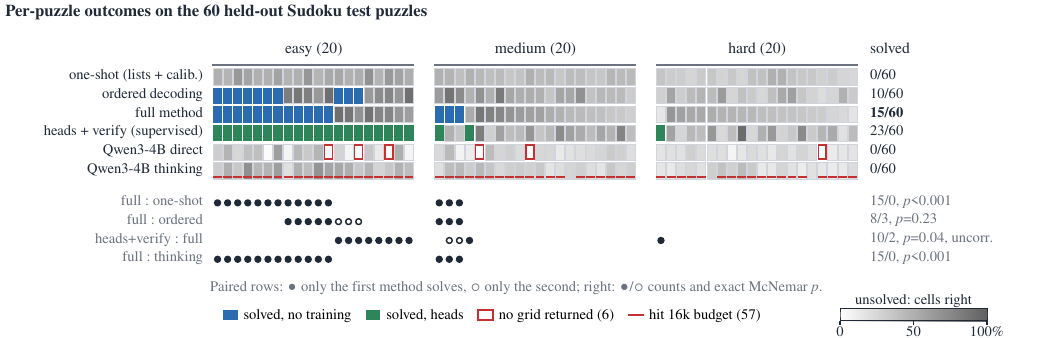}
\caption{\textbf{Per-puzzle outcomes on the 60 held-out Sudoku test puzzles.} Columns: puzzles, grouped by level.
Rows: methods; coloured cells are solved puzzles and grey shading gives the fraction of empty cells correct. Bottom
rows: discordant puzzles for each paired comparison, with counts and exact McNemar $p$ (heads+verify vs.\ full is
uncorrected). Red outline: Qwen3-4B direct answer with no parseable grid; red underline: thinking chain cut at the
16k-token budget.}
\label{fig:outcomes}
\end{figure*}

\section{The controller and the frozen model}\label{app:architecture}

Figure~\ref{fig:architecture} summarises how the procedure of \S\ref{sec:method} divides the work. The controller is
ordinary code. It writes the state the model sees (the rules in one sentence, the board as a text grid with the target
cell marked, and one line per unit listing the digits that unit already contains), chooses which cells to query,
divides out the per-solve digit prior and ranks cells by calibrated margin, writes confident answers into the board, and
erases the cells the model names during verification. The frozen decision model makes every judgment about digits and
repeats, through three question types: which digit belongs in the marked cell (a distribution over the nine digits),
whether a unit contains a digit more than once (yes or no), and which digit is repeated (a distribution over the nine
digits). Every question offers all of its options, so the code never narrows the choice.

The dashed line is the protocol boundary of \S\ref{sec:setting}: the code never checks or applies a constraint. It does
state the rules and restate unit contents, and the unit lists are the main qualification of the no-rules claim, since
much of the gain depends on them (\S\ref{sec:sudoku}); they name the digits a unit has and never the digits that are
still possible. The lock threshold and the rule of returning the board with the fewest flagged units are decisions of
the code, made from the model's answers.

The bottom row places the design between two common ways of combining language models with constraint reasoning. In
tool-executed pipelines a language model translates the problem into a program or formal specification, and a solver
checks and applies the constraints~\citep{gao2023pal,pan2023logiclm,ye2023satlm,olausson2023linc}. Trained neural
solvers such as recurrent relational networks~\citep{palm2018rrn} and SATNet~\citep{wang2019satnet} learn the
constraints from task data. In our setting the constraint judgments come from a frozen model that was trained for
neither task, and the code only decides what to ask and what to write back.

\section{Per-puzzle outcomes on the Sudoku test set}\label{app:outcomes}

Figure~\ref{fig:outcomes} shows every test puzzle for six of the methods in Table~\ref{tab:main}. Columns are the 60
held-out puzzles, grouped by level and sorted by how many methods solve them; rows are methods. Solved puzzles are
coloured, and unsolved puzzles are shaded by the fraction of empty cells filled correctly. The rows at the bottom mark
the discordant puzzles behind the four exact McNemar tests of \S\ref{sec:sudoku}: the full method against one-shot
prediction (\xiPBestOneshot), against confidence-ordered decoding alone (\xiPBestMargin), against Qwen3-4B thinking
(\xiPBestQThink), and the supervised heads with verification against the full method (\xiPHeadsBest, uncorrected).

Two points are easier to see here than in Table~\ref{tab:main}. First, the training-free solves are all on easy and
medium puzzles (\benchBestEasySolved{} easy and \benchBestMediumSolved{} medium for the full method), and the hard
columns stay unsolved for every method except one puzzle solved with the supervised heads. Second, the step from
confidence-ordered decoding to the full method is not a uniform gain: the full method solves eight puzzles that ordered
decoding alone misses and misses three that it solves, which is why that comparison is not significant. For Qwen3-4B,
red outlines mark the six direct answers that contain no parseable grid, and red underlines mark the \xiQThinkCut{}
thinking chains that reached the 16k-token budget, so the thinking row records truncated attempts rather than finished
ones. The discordant counts and the six unparseable answers are computed from the per-puzzle result files for this
figure; the solve counts and $p$-values are those reported in the main text. The supervised heads without verification
(\benchProbeLinAllSolved) are omitted.

\end{document}